\documentclass[conference]{IEEEtran}
\usepackage{times}
\newcommand{\algacro}{RoboEden}
\usepackage{graphicx}
\usepackage{array,booktabs,multirow,wrapfig}
\usepackage{xcolor}

\newsavebox{\sceneimage}
\newcommand{\scenepanel}[2]{%
  \sbox{\sceneimage}{#1}%
  \leavevmode\rlap{\usebox{\sceneimage}}%
  \makebox[\wd\sceneimage][l]{%
    \kern2pt\raisebox{2pt}[\ht\sceneimage][0pt]{%
      \setlength{\fboxsep}{1.5pt}%
      \colorbox{white}{\normalfont\footnotesize #2}}}}
\usepackage{amsmath,amsfonts}
\usepackage[numbers]{natbib}
\usepackage{multicol}
\usepackage[bookmarks=true]{hyperref}

\title{\algacro{}: Learning Reusable Robot Skills from Scene Observations through Self-Tasked Practice}
\author{%
  \IEEEauthorblockN{%
    \textbf{Wenjing Tang}\textsuperscript{1,2*\S},
    \textbf{Jintian Cai}\textsuperscript{1,2*},
    \textbf{Yuan Liu}\textsuperscript{1,2},
    \textbf{Jingwen Shang}\textsuperscript{3},
    \textbf{Siwei Chen}\textsuperscript{4},
    \textbf{Cewu Lu}\textsuperscript{1,2},
    \textbf{Panpan Cai}\textsuperscript{1,2\dag}}
  \IEEEauthorblockA{%
    \textsuperscript{1}Shanghai Jiao Tong University \quad
    \textsuperscript{2}Shanghai Innovation Institute \quad
    \textsuperscript{3}East China Normal University \quad
    \textsuperscript{4}Autolife Robotics}}

\begin{document}
\maketitle

{\renewcommand{\thefootnote}{*}%
  \footnotetext{Equal contribution.}%
}
{\renewcommand{\thefootnote}{\S}%
  \footnotetext{Wenjing Tang is a visiting student at Shanghai Innovation Institute.}%
}
{\renewcommand{\thefootnote}{\dag}%
  \footnotetext{Corresponding author: \texttt{cai\_panpan@sjtu.edu.cn}}%
}

\begin{abstract}
Household robots must be prepared to perform a wide range of tasks unknown before deployment. While vision-language model (VLM) agents can reason about unfamiliar tasks, repeated online inference is costly, and acquiring skills through physical practice can be time-consuming and unsafe. We introduce \algacro{}, a framework that leverages passive observations of the target scene to structure self-directed practice and acquire maximally reusable skills before deployment. Given a video of the target scene, \algacro{} reconstructs an interactive digital scene, imagines diverse long-horizon tasks, and organizes them into a multi-task graph to schedule practice that maximizes skill reusability, diversity, and learning efficiency. A multi-agent coding team synthesizes and refines skill policies through closed-loop trials, building skill and experience libraries. At deployment, an online planner leverages both libraries for new user requests, while the skill policies adaptively compute motion trajectories from current observations by combining geometric processing with motion planning tools. Across four simulated household scenes and their variants, offline-trained \algacro{} achieves 98.6\% overall success and 100\% on long-horizon tasks requiring up to 24 actions, while substantially reducing online inference costs. Its online-only variant achieves 67.4\% overall success, outperforming an existing online baseline by 22.9 percentage points. Preliminary real-world experiments further demonstrate zero-shot skill transfer.
\end{abstract}

\section{Introduction}
\label{sec:introduction}
When a robot enters a new household environment, it may not know what tasks its users will ask it to perform. However, the environment itself suggests a range of potential tasks through the objects present and their affordances. \emph{Can a robot anticipate these tasks and acquire reusable skills before receiving any task instructions, without expert demonstrations or physical practice in the target environment?}

Recent advances in vision-language models (VLMs) enable robots to reason about unfamiliar tasks and directly invoke perception and control tools~\citep{yuan2026unirua,guo2026robodawn}. However, repeated inference over low-level actions incurs substantial costs, particularly for long-horizon tasks. Code as Policies~\citep{liang2023codeaspolicies} offers an alternative by encapsulating such reasoning into executable skill programs. Recent work acquires these programs through practice on given tasks~\citep{lu2026aspire} or self-directed play in simulation~\citep{zhang2026rats}. Yet physical practice is slow and unsafe, and skills from pre-existing simulated scenes may not transfer well to the target scene. Moreover, how to select practice tasks to maximize the utility of learned skills remains an open question.

\begin{figure*}[!t]
  \centering
  \includegraphics[width=0.9\textwidth]{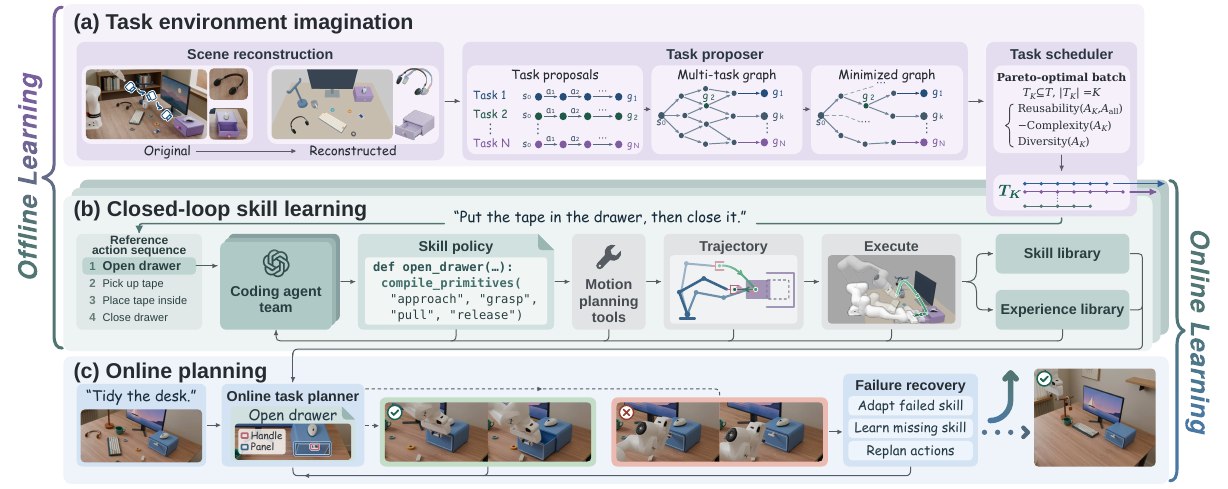}
  \caption{Overview of \algacro{}.}
  \label{fig:overview}
\end{figure*}

We hypothesize that a robot can learn reusable skills in a reconstructed scene without demonstrations or physical trials, by practicing shared subtasks offline and decoupling VLM planning from geometry-conditioned motion. To investigate this hypothesis, we introduce \algacro{}\footnote{Project page: \url{https://www.ropl.ai/RoboEden/}.} (Fig.~\ref{fig:overview}). Given a video of the target scene, \algacro{} reconstructs an interactive digital scene and imagines a wide range of long-horizon tasks afforded by it. It compiles these tasks into a \emph{unified multi-task graph} minimizing edge count while keeping all task goals reachable, and schedules practice to maximize skill reusability, diversity, and learning efficiency.

Guided by this schedule, a multi-agent coding team synthesizes reusable skill policies and refines them via closed-loop trials in the reconstructed scene. Rather than encoding scene-specific motions, these policies combine geometric processing with motion planning tools to adaptively compute trajectories from current observations. Policies verified both in isolation and across skill handoffs in multi-step tasks enter a shared \emph{skill library}. An \emph{experience library} captures transferable lessons from successes and failures to guide subsequent learning and planning. At deployment, an online planner leverages both libraries for new user requests, concentrating VLM reasoning on semantic grounding and skill selection while delegating geometry-conditioned motion to the skill policies.

We evaluate \algacro{} across four cluttered simulated household scenes (up to 23 movable objects and articulated furniture) and their out-of-distribution variants, alongside initial zero-shot real-world transfer trials. Offline-trained \algacro{} achieves \emph{98.6\%} overall and \emph{100\%} long-horizon success while substantially reducing online latency and token cost. Its online-only variant achieves \emph{67.4\%} overall success, outperforming an existing online baseline by \emph{22.9} percentage points. Preliminary real-world experiments further demonstrate zero-shot transfer of the learned skills and experience.

\section{Related Work}
\label{sec:related-work}
\noindent\textbf{Online manipulation agents.}
Recent agents~\citep{yuan2026unirua,guo2026robodawn} pair VLMs with perception and control interfaces to handle novel instructions without offline training.
Because they lack persistent, pre-verified skill abstractions, repeated subtasks trigger redundant VLM reasoning, while unverified low-level actions compound collisions and execution errors over long horizons.

\noindent\textbf{Learning skill programs.}
Prior work turns VLM reasoning into reusable code along a spectrum of autonomy: Code as Policies~\citep{liang2023codeaspolicies} runs open-loop without execution feedback; ASPIRE~\citep{lu2026aspire} uses trial feedback but relies on human-specified tasks; and RATs~\citep{zhang2026rats}, closest to ours, proposes playful simulated tasks, yet treats short-horizon tasks independently in pre-existing scenes without consolidating shared subtasks or optimizing practice order for a target workspace.

Unlike both, \algacro{} schedules offline skill learning in a reconstructed target scene and decouples online planning from motion without demonstrations or physical trials.

\section{\algacro}
\label{sec:method}

\algacro{} (Fig.~\ref{fig:overview}) receives a target scene and an observation video that shows the scene from multiple viewpoints and illustrates the motion of articulated objects. During development, it receives \emph{no task} to accomplish, \emph{no demonstrations} of target tasks, and \emph{no budget for physical practice} in the target scene. Its objective is to learn offline a \emph{skill library} that supports a broad range of tasks in the scene and develop an \emph{online task planner} that selects and combines the learned skills based on scene observations and user instructions for new tasks. Each learned skill shall also provide feedback on its execution outcome and diagnostics, for online failure recovery.

\subsection{Self-Tasked Offline Skill Learning}
During offline learning, \algacro{} reconstructs an interactive digital scene and proposes diverse tasks suited to it (Fig.~\ref{fig:overview}(a)). A coding agent team practices these tasks in the reconstructed scene, develops and verifies skill policies, and uses trial lessons to build the online task planner (Fig.~\ref{fig:overview}(b)).

\begin{figure*}[!t]
  \centering
  \includegraphics[width=0.9\textwidth]{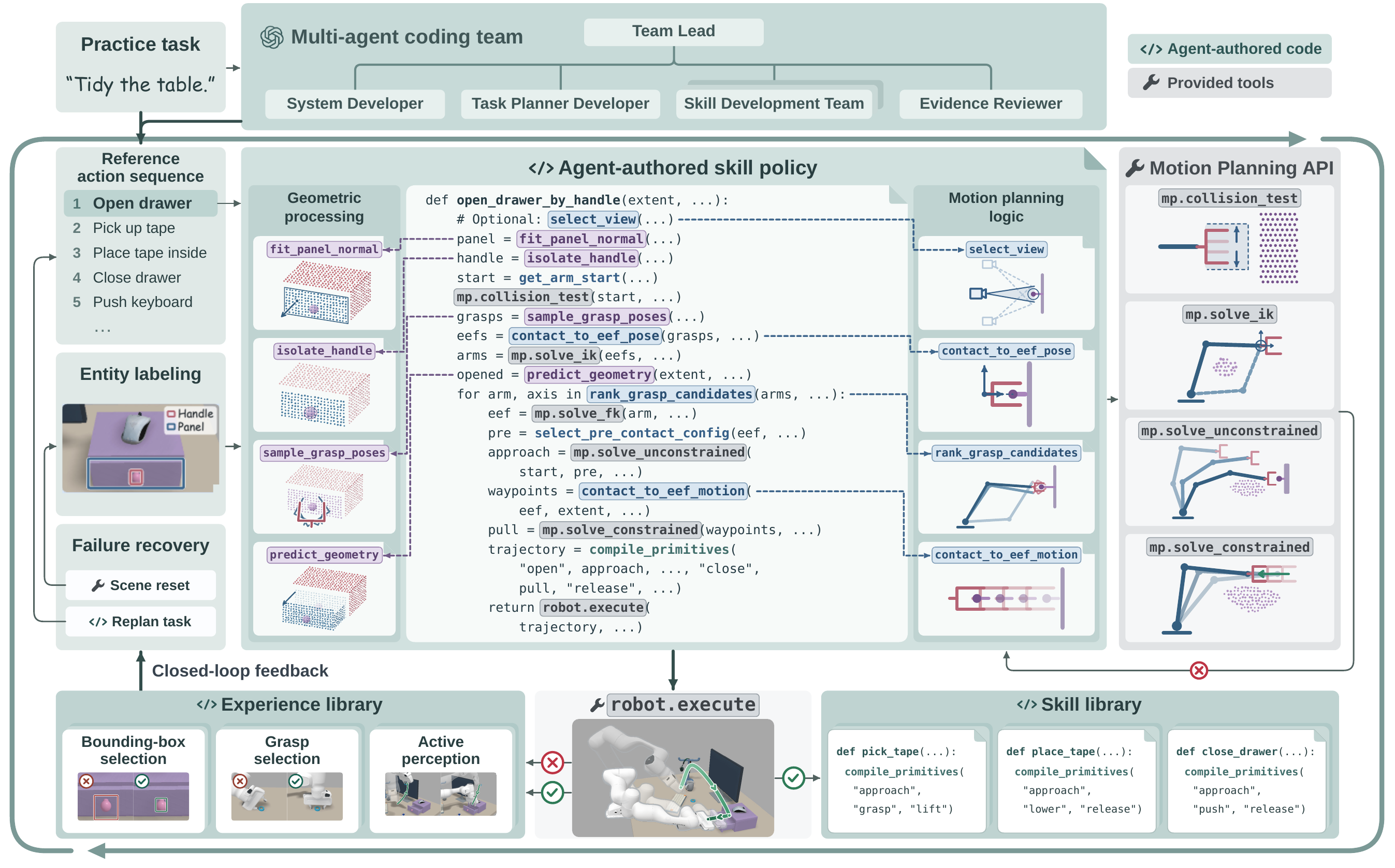}
\caption{Closed-loop skill learning for opening a drawer in the ``Tidy the table'' task. The multi-agent coding team writes code to locate the handle and specify the grasp and pull, while provided motion planning tools solve for a feasible trajectory and trial feedback guides revision. The skill library stores verified policies; the experience library records lessons on bounding-box selection, grasp selection, and active perception for future learning and online planning.}
  \label{fig:skill-learning}
\end{figure*}

\subsubsection{Scene observation and digitization}
The scene observation video provided to \algacro{} includes comprehensive views of the object arrangement and close-ups of object geometry and parts the robot can interact with. It also shows how parts of articulated objects move during interaction. The system segments objects using SAM 3~\citep{carion2025sam3} and reconstructs individual 3D object models using SAM 3D Objects~\citep{sam3dteam2025sam3d}. It edits them programmatically via Blender~\citep{blender2025} and generates collision models via CuACD~\citep{shi2026cuacd} to build the interactive scene. For articulated objects, the reconstruction agent iteratively adjusts the articulation parameters to match the simulated part motion to the motion observed in the video.

\subsubsection{Task imagination and graph construction}
A VLM agent proposes a comprehensive set of long-horizon tasks suited to the reconstructed scene and uses PDDL~\cite{mcdermott1998pddl} planning to generate a sequence of symbolic actions and states for each task (typically 4--30 actions). Each task's initial state assigns truth values only to task-relevant predicates. We combine the sequences into a \emph{directed multi-task graph} \(G=(V,E)\). The common start state \(s_0\) combines all tasks' initial assignments, and the terminal set \(V_{\mathrm{goal}}\subseteq V\) contains their goal states. Other nodes retain their original partial assignments and action edge connections. We then merge nodes with identical assignments and consolidate repeated transitions with identical preconditions and effects. We further add an implication edge \(s_b\to s_a\) if every grounded literal in \(s_a\) also appears in \(s_b\). This edge requires no robot action, as satisfying \(s_b\) also satisfies \(s_a\). Next, we minimize the number of edges in \(G\) while preserving a directed path from \(s_0\) to every goal in \(V_{\mathrm{goal}}\). We solve this unit-cost directed Steiner tree problem via mixed-integer programming~\cite{wong1984steiner}. This encourages edge sharing across tasks, yielding a tree rooted at \(s_0\) whose leaves are goal states.

\subsubsection{Task scheduling}
In each offline learning round, \algacro{} selects \(K\) tasks from the pending set \(T\) for parallel practice. Let \(A_K\) be the actions along the start-to-goal paths of the selected tasks \(T_K\), and \(A_{\mathrm{all}}\) all actions in the minimized multi-task graph. A VLM agent groups actions in \(A_{\mathrm{all}}\) by their intended effects and how they manipulate objects, assuming skill or experience reusability within each action category.

The scheduler seeks a Pareto-optimal batch:
\begin{equation}
\max_{T_K\subseteq T,\;\lvert T_K\rvert=K}
\begin{pmatrix}
\operatorname{Reusability}(A_K,A_{\mathrm{all}})\\
-\operatorname{Complexity}(A_K)\\
\operatorname{Diversity}(A_K)
\end{pmatrix}.
\end{equation}

Let \(c(a)\) denote the category of action \(a\) and \(C_K=\{c(a):a\in A_K\}\) the set of categories covered by the batch \(T_K\).
\(\operatorname{Reusability}(A_K,A_{\mathrm{all}})=|\{a\in A_{\mathrm{all}}:c(a)\in C_K\}|\) counts the actions in the task graph whose categories are covered by the batch.
\(\operatorname{Complexity}(A_K)=|A_K|\) counts the actions to practice, and \(\operatorname{Diversity}(A_K)=|C_K|\) counts their distinct categories. From all Pareto-optimal \(K\)-task batches, a VLM agent uses commonsense reasoning to select one for parallel practice.
Across rounds, the proposer and scheduler locally update~\(G\) upon reaching unmodeled states, while subtask edits from the coding team (Sec.~\ref{sec:closed-loop-skill-learning}) are written back to~\(G\).

\subsection{Closed-Loop Multi-Agent Learning}
\label{sec:closed-loop-skill-learning}
Given a practice task and its reference action sequence, a multi-agent coding team works through it to acquire the necessary skills.
At each step, the team consults the skill library~$\Pi$ to reuse, revise, or develop a skill, and may add, revise, or merge subtasks.
Each skill policy~$\pi_{i}$ maps scene observations annotated with 2D bounding boxes and semantic labels to a motion trajectory that produces the intended effect.
Figure~\ref{fig:skill-learning} shows a learned policy for the open-drawer skill and its development workflow.
A learned policy typically compiles a sequence of object-centric motion primitives.
Each primitive combines agent-authored geometric processing with provided perception and grasp utilities to formulate a planning problem solved by motion planning tools.

\subsubsection{External tools}
We provide perception and grasp utilities that perform multi-view point-cloud fusion over boxed RGB-D regions and offer a customizable 6-DoF grasp synthesizer to generate and score grasp candidates.
We also provide motion planning tools for collision checking, forward and inverse kinematics, unconstrained planning via VAMP~\citep{thomason2024vamp,ramsey2024capt}, and constrained planning via IK tracking with collision avoidance.
All tools support batched parallel solving.
We also support joint search over grasp candidates, IK solutions, and paths so earlier choices account for later motion stages.

\subsubsection{Code demonstrations}
We further provide code examples for grasping and lifting an object, placing it on a horizontal surface, and moving the camera to observe a target.
Built on the provided utilities, these examples illustrate basic geometric processing implementations---such as geometric filtering, surface fitting, and held-object estimation---to formulate simple planning problems and camera view constraints for the motion planning tools.
They also demonstrate how to return diagnostic information when planning cannot proceed.
These examples are scene- and task-agnostic and serve solely as references; when learning new skills, agents typically author new, skill-specific geometric processing and planning functions from the action requirements, prior experience, and trial feedback.

\subsubsection{Multi-agent coding team}
Using the provided tools and code examples, a hierarchical team of VLM agents builds a low-level skill library~$\Pi$, a shared experience library~$\mathcal{M}$, and a high-level online task planner.
The \emph{Team Lead} coordinates development across subagents and makes key decisions, including when to retry, reuse, revise, or develop a skill, when to add, revise, or merge subtasks (updating~$G$), and when to replan the task.
At the second level, the \emph{System Developer} maintains and logs the runtime environment.
The \emph{Task Planner Developer} builds and evaluates the online task planner, incorporating transferable experience from~$\mathcal{M}$ into its prompts.
The \emph{Skill Development Lead} directs the Skill Development Team---specialists in manipulation, active perception, robustness, and efficiency---to implement, verify, and optimize skill policies in the digital scene and manage cross-skill state handoffs.
Finally, the \emph{Evidence Reviewer} audits trial evidence from subagents, skill policies, motion planners, and low-level execution, focusing on reported failures and their solutions, and reports key findings to the Team Lead.

\subsubsection{Skill and experience libraries}
A skill policy enters the skill library~$\Pi$ only after passing both standalone and long-horizon full-task tests.
In parallel, drawing on the Evidence Reviewer's findings, the Team Lead records reusable experience in~$\mathcal{M}$ to inform subsequent skill learning and online task planning.
Typical entries in~$\mathcal{M}$ include (a)~\emph{bounding-box selection}, identifying 2D boxes that support reliable grasp analysis; (b)~\emph{grasp selection}, capturing grasp poses that facilitate subsequent motions; and (c)~\emph{active perception}, indicating which actions require a focused observation before execution.

\subsection{Online Planning and Adaptation}
After offline practice on the multi-task graph~\(G\), \algacro{} deploys the online task planner with the learned skill library~\(\Pi\) and experience library~\(\mathcal{M}\) to the target scene.
Given a user instruction, the planner uses the latest scene observations to select the next action.
It may invoke an active perception skill for a focused view of a relevant object or part.
For a manipulation skill, it annotates the entities of interest with 2D bounding boxes and semantic labels, then instantiates the corresponding policy in~\(\Pi\) to plan and execute a trajectory.
During execution, the planner monitors outcomes and diagnostics, deciding whether to retry or replan upon failure.

With online adaptation enabled, \algacro{} invokes the same closed-loop learning pipeline in the target scene to adapt failed skills or develop new ones for unexpected physical states and action constraints.
These updated policies enter~\(\Pi\) for reuse in subsequent steps.
Without offline learning, \algacro{} learns a skill library from scratch through direct interaction with the target scene.
In our experiments, we refer to this setting as the \emph{online learning} variant of \algacro{}.

\section{Experiments}
\label{sec:evaluation}
\subsection{Experimental Setup}

\begin{figure}[!ht]
  \centering
  \resizebox{.8\columnwidth}{!}{\vbox{\offinterlineskip
    \hbox{\scenepanel{\includegraphics[width=.495\columnwidth]{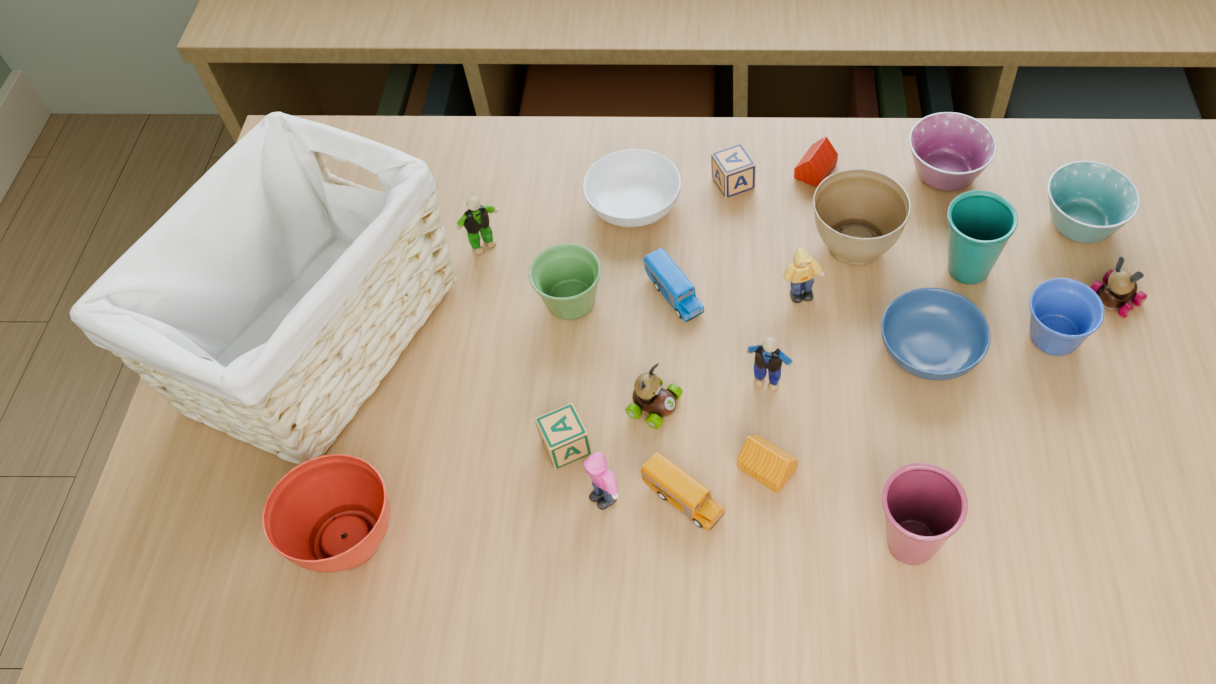}}{(a)~Cluttered tabletop}\kern.01\columnwidth\scenepanel{\includegraphics[width=.495\columnwidth]{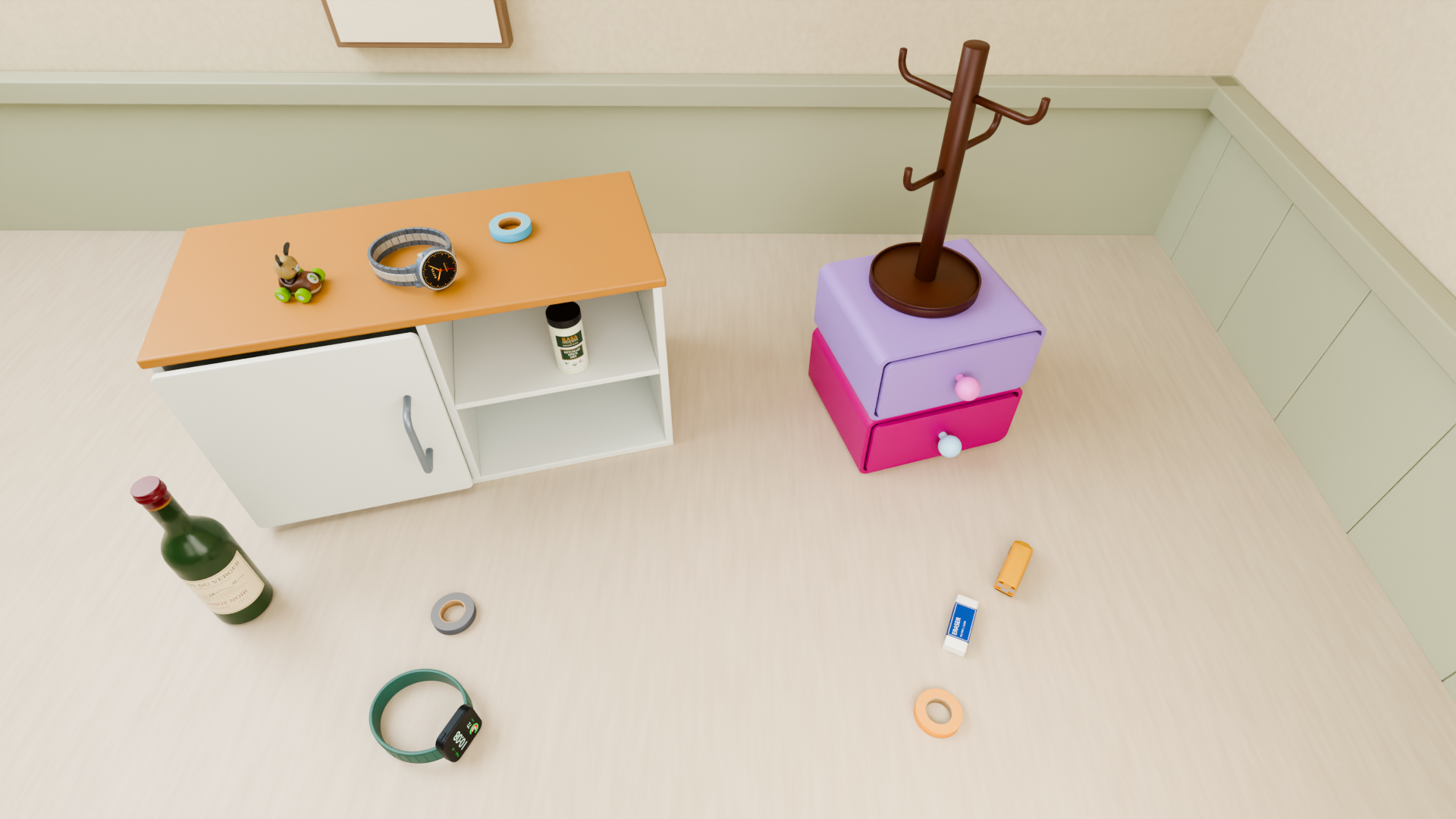}}{(b)~Cabinet and drawers}}%
    \kern.01\columnwidth
    \hbox{\scenepanel{\includegraphics[width=.495\columnwidth]{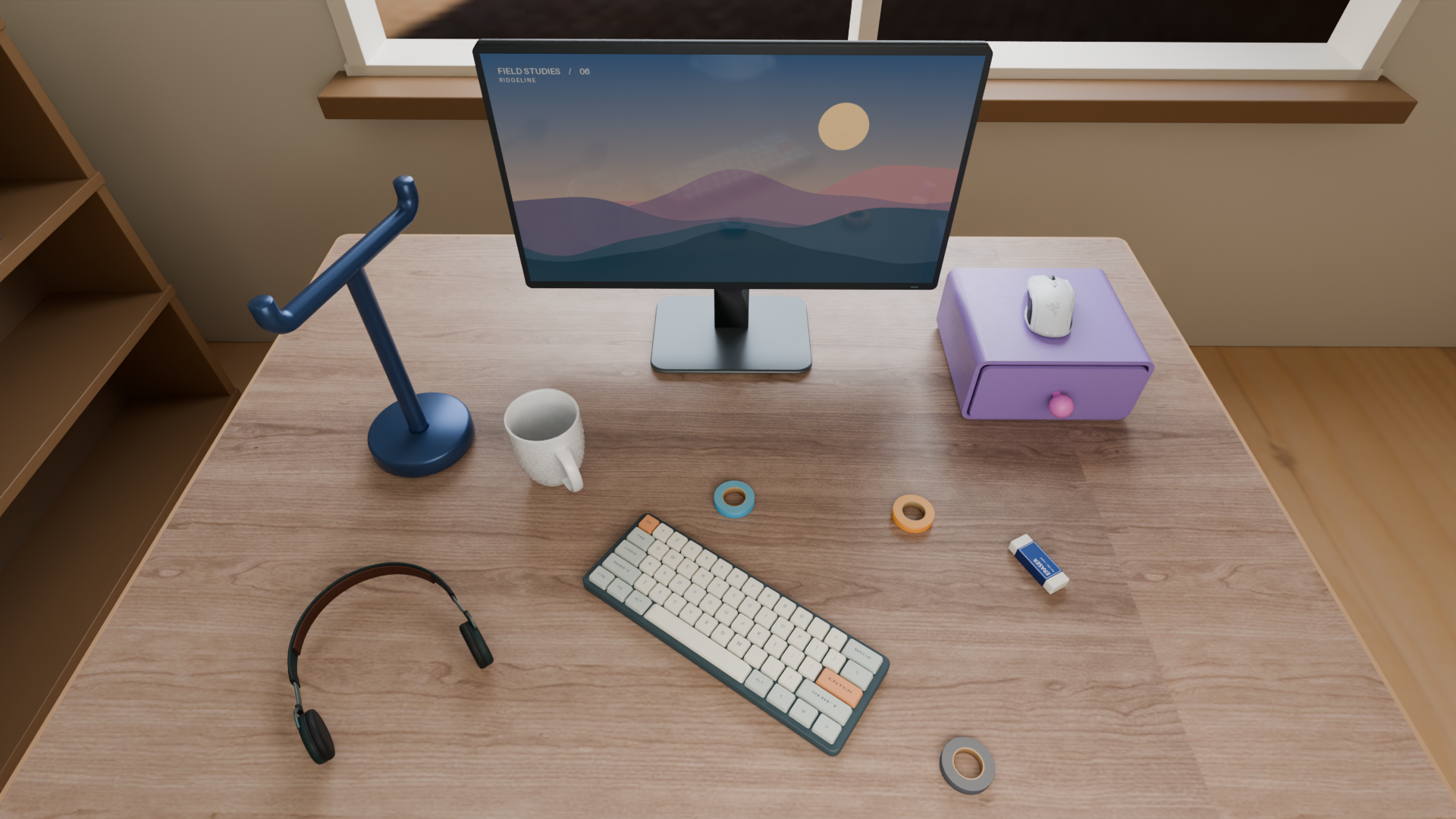}}{(c)~Workstation desk}\kern.01\columnwidth\scenepanel{\includegraphics[width=.495\columnwidth]{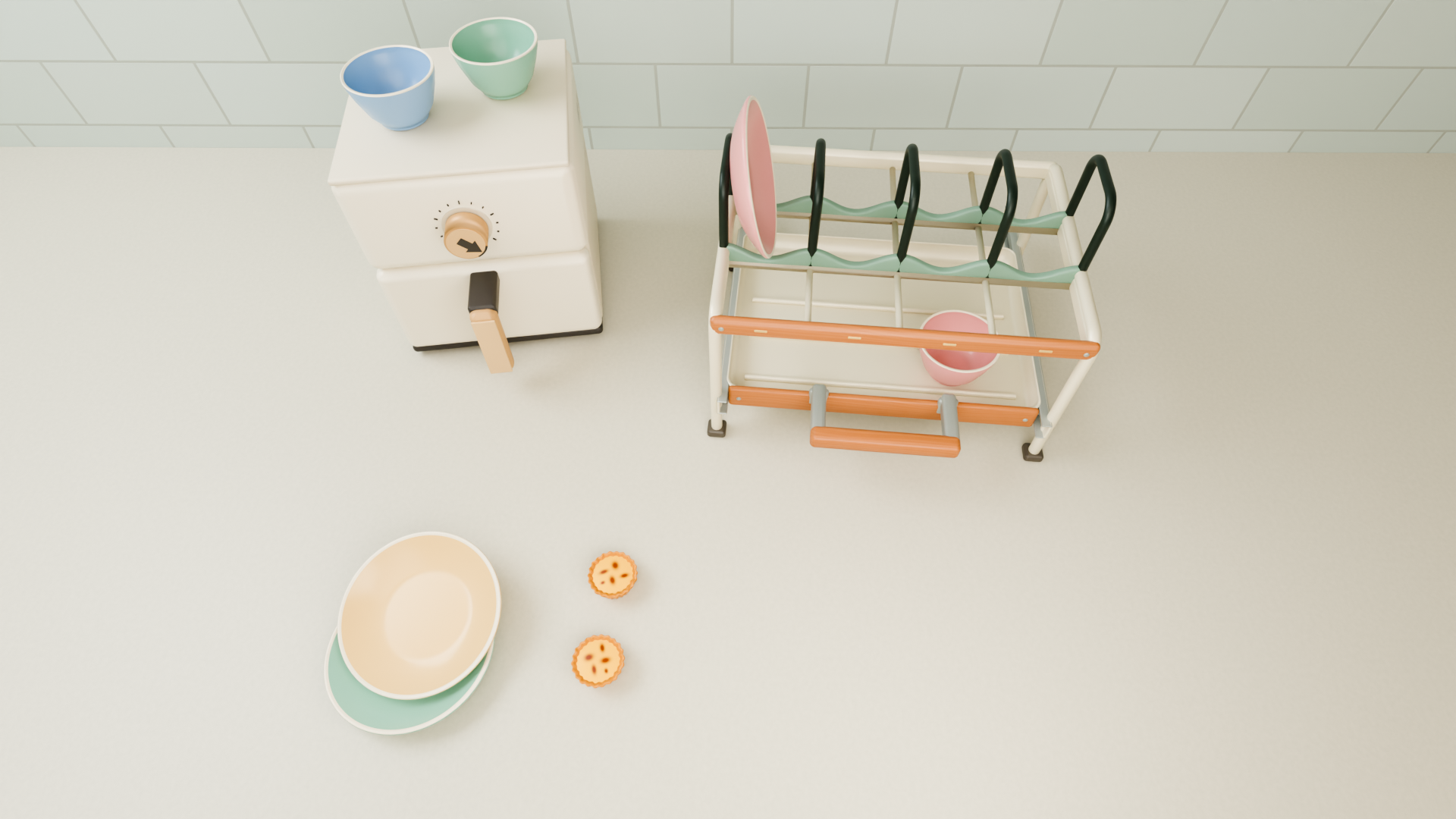}}{(d)~Kitchen counter}}%
  }}\par
  \caption{Evaluation scenes.}
  \label{fig:experimental-scenes}
\end{figure}

\noindent\textbf{Scenes.}
We evaluate four cluttered SAPIEN~\citep{xiang2020sapien} household scenes with up to 23 movable objects, articulated furniture, and appliances (Fig.~\ref{fig:experimental-scenes}), each using a Franka Research~3 arm with fixed and wrist RGB-D cameras.
All offline learning runs on scenes reconstructed from rendered videos.

\begin{figure*}[!t]
  \centering
  \includegraphics[width=\textwidth]{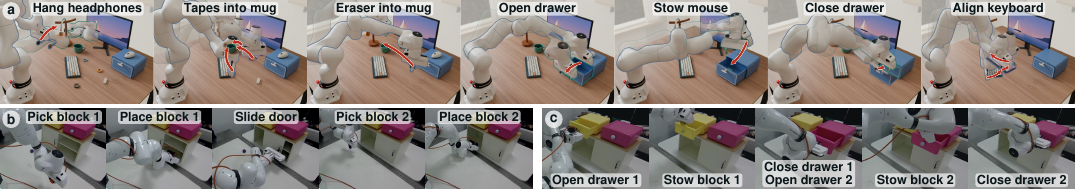}
  \caption{Task executions by \algacro{}. (a) In simulation, the robot clears a desk in 18 skill executions. Each panel shows a sequence of actions; the keyboard-alignment step uses a skill policy revised through online adaptation. (b, c) In the real world, the robot places two blocks in separate compartments of a sliding-door cabinet (b) or in separate drawers and closes them (c).}
  \label{fig:desk-clearing-execution}
\end{figure*}

\noindent\textbf{Tasks.}
For each scene, we design nine evaluation tasks---three per horizon---classified by the human-estimated minimum number of actions~\(n\) with per-episode thinking time limits: short (\(n\leq5\), 5~min), medium (\(6\leq n\leq15\), 10~min), and long (\(16\leq n\leq24\), 15~min; e.g., Fig.~\ref{fig:desk-clearing-execution}(a)).

\noindent\textbf{Variants.}
We test original scenes and three out-of-distribution variants in (i)~object placement, (ii)~texture/lighting, or (iii)~object shape (144 episodes; 48 per horizon).

\subsection{Baselines}
We compare \algacro{} against one offline and two online-only baselines:
(i)~\textbf{RATs\(^{*}\)}~\citep{zhang2026rats}, which acquires code skills via self-directed play and, lacking scene reconstruction, runs in our reconstructed scenes under its default setup (50 tasks/scene, up to 5 attempts each) with its online planner;
(ii)~\textbf{uni-robot-agent}~\citep{yuan2026unirua}, which plans online by invoking shared perception and control tools via a unified harness;
and (iii)~\textbf{\algacro{}-online}, our online variant that retains the skill framework to learn skills on demand and isolate the effect of offline practice.
All methods use GPT-6.2 Astra~\citep{openai2026gpt62systemcard} at medium reasoning effort for offline learning and online planning.

\subsection{Comparison Results}
\begin{wraptable}{r}{.584\columnwidth}
  \centering
  \caption{OFFLINE SKILL LEARNING}
  \label{tab:offline-learning}
  \footnotesize
  \setlength{\tabcolsep}{0pt}
  \begin{tabular*}{\linewidth}{@{\extracolsep{\fill}}l@{\hspace{1.5pt}}*{4}{w{c}{15.4pt}}@{\hspace{2.6pt}}*{4}{w{c}{11.2pt}}@{}}
    \toprule
    \multirow{2}{*}{\textbf{Method}}
      & \multicolumn{4}{c}{\shortstack{\textbf{Weighted tokens}\\\textbf{(M)}~$\downarrow$}}
      & \multicolumn{4}{c}{\shortstack{\textbf{Final}\\\textbf{skills}}} \\
    \cmidrule(lr){2-5} \cmidrule(lr){6-9}
      & (a) & (b) & (c) & (d)
      & (a) & (b) & (c) & (d) \\
    \midrule
    RATs\(^{*}\)
      & 11.2 & 10.5 & 8.0 & 8.2
      & 9 & 7 & 13 & 12 \\
    \textbf{\algacro{}}
      & 3.0 & 10.2 & 5.9 & 5.3
      & 9 & 16 & 14 & 13 \\
    \bottomrule
  \end{tabular*}
\end{wraptable}

\begingroup\rightskip=0pt plus 1em\relax
\noindent\mbox{\textbf{Offline skill learning.}} Practicing 50 independent tasks per scene incurs higher GPT-6.2 Astra~\citep{openai2026gpt62systemcard} API-weighted token cost (excluding reconstruction) for RATs\(^{*}\) (Table~\ref{tab:offline-learning}), whereas \algacro{} consolidates shared steps into a minimized multi-task graph (14 tasks per scene on average) and schedules skill reuse to avoid redundant development.
Moreover, despite practicing far more tasks, RATs\(^{*}\) proposes only short-horizon ones (e.g., single-object pick-and-place) and achieves only 17.0\% practice success (vs.\ 100\% for \algacro{}), struggling to find reliable trajectories even for grasping small objects in clutter.
As a result, the two methods end up with comparable final skill counts per scene on average (10.3 for RATs\(^{*}\) vs.\ 13.0 for \algacro{}).
Because the skills learned by RATs\(^{*}\) still lack both long-horizon coverage and reliability, it scores 0\% across all evaluation tasks and is omitted from the online comparisons below.\par
\endgroup

\begin{figure}[!htbp]
  \centering
  \includegraphics[width=\columnwidth]{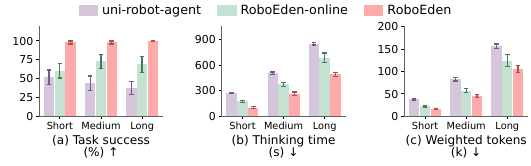}
  \caption{Online planning by task horizon. Thinking time and weighted token use are reported only for each method's successful trials. Each bar represents the average value with standard error.}
  \label{fig:online-performance}
\end{figure}

\noindent\textbf{Online planning and skill reuse.}
Across 144 episodes, \algacro{} achieves 98.6\% success overall and 100\% on long-horizon tasks. It averages 31.9--43.9\% less thinking time and 19.6--35.1\% fewer weighted tokens per successful trial than the two online-only baselines (Fig.~\ref{fig:online-performance}).
Across scene variants, 96.6\% of test-time actions directly reuse offline skills (3.4\% adapt online, e.g., Fig.~\ref{fig:desk-clearing-execution}(a)), confirming that decoupling semantic selection from geometry-conditioned motion yields generalization rather than memorization.

\noindent\textbf{Impact of offline learning.}
Comparing \algacro{} with \algacro{}-online (67.4\% overall, higher thinking time and token cost) highlights two benefits of offline learning.
First, writing and debugging skills on the fly incurs heavy inference overhead and frequent timeouts, which offline learning amortizes beforehand.
Second, without a resettable digital scene, failed online attempts on delicate actions (e.g., hanging headphones) disrupt the workspace and force costly recovery; pre-verifying policies in isolation and across multi-step handoffs with the experience library mitigates such failures.

\noindent\textbf{Impact of the skill framework.}
Even without offline learning, \algacro{}-online outperforms uni-robot-agent at every horizon by 22.9 percentage points overall and 31.3 on long-horizon tasks (68.8\% vs.\ 37.5\%), at lower inference cost per successful trial.
Lacking payload-aware collision avoidance and reusable skills, uni-robot-agent frequently disrupts the scene and reasons from scratch as horizon grows.
Conversely, \algacro{}-online pairs payload-aware motion planning with skill accumulation for stable performance across horizons.

\noindent\textbf{Execution safety.}
We evaluate execution safety via scene disruptions (e.g., dropped plates or toppled containers, including recovered cases).
Disruptions occur in only 1.4\% of trials for \algacro{}, vs.\ 10.4\% for \algacro{}-online and 18.1\% for uni-robot-agent, indicating that our comprehensive motion planning suite cuts unsafe interactions nearly in half while offline pre-verification removes most remaining risks.

\subsection{Skill and Task-Graph Development}
\label{sec:skill-graph-development}
\begin{figure}[!t]
  \centering
  \includegraphics[width=0.9\linewidth]{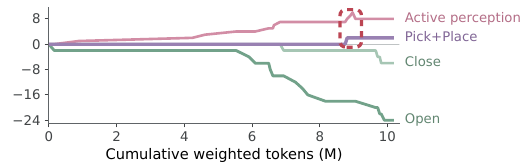}
  \caption{Changes in task-graph edge counts relative to the initial PDDL decomposition in scene~(b), plotted against cumulative weighted tokens.}
  \label{fig:cd001-skill-graph}
\end{figure}

Closed-loop practice in scene~(b) co-evolves the task graph and skill abstractions (Fig.~\ref{fig:cd001-skill-graph}; dashed box: local update).

\noindent\textbf{Adaptive task decomposition granularity.}
While \emph{Pick} and \emph{Place} edge counts stay near their initial values (combined \(+2\)), \emph{Open} and \emph{Close} edges decrease by 24 and 6, respectively.
Instead of implementing each articulated routine as three separate subtasks (e.g., \emph{approach}, \emph{grasp}, \emph{pull}), the coding team merges it into a single multi-primitive skill policy (Fig.~\ref{fig:skill-learning}).

\noindent\textbf{Active perception.}
The initial task graph contains no perception actions, yet \emph{Active perception} edges increase by 8 during offline practice.
When the fixed camera has a poor target view, the coding team adds wrist-camera positioning steps before manipulation and records in~\(\mathcal{M}\) which actions require active perception.
Conversely, in the dashed-box update, previously added active perception steps are removed once adding a pick-and-place step makes the extra sensing unnecessary.

\subsection{Zero-shot Transfer to the Real World}
Pending end-to-end real-world evaluation, we test zero-shot sim-to-real transfer by directly deploying scene~(b)'s offline skill and experience libraries (Fig.~\ref{fig:experimental-scenes}) to a physical workspace with similar furniture.
Across both multi-step tasks in Fig.~\ref{fig:desk-clearing-execution}(b, c) (3 trials each, varied object and furniture placements), \algacro{} succeeds in all 6 trials (100\%).

\section{Conclusion}
We presented \algacro{}, which turns passive scene observations into structured offline practice for reusable skills before deployment.
Preliminary results show that decoupling VLM planning from geometry-conditioned skills yields reliable long-horizon manipulation, lower cost, and initial zero-shot real-world transfer.

\clearpage
\bibliographystyle{plainnat}
\bibliography{references}

\end{document}